\documentclass[10pt,twocolumn,letterpaper]{article}

\usepackage{wacv}              % To produce the CAMERA-READY version
\usepackage[accsupp]{axessibility}  % Improves PDF readability for those with disabilities.

\definecolor{wacvblue}{rgb}{0.21,0.49,0.74}
\usepackage[pagebackref,breaklinks,colorlinks,allcolors=wacvblue]{hyperref}
\usepackage{amsmath,amssymb}
\usepackage{bm}
\usepackage{graphicx}
\usepackage{booktabs}
\usepackage{multirow}
\usepackage{xcolor}
\usepackage{tikz}
\usetikzlibrary{arrows.meta,positioning,fit,calc,backgrounds,shapes.geometric,matrix}

\def\wacvPaperID{17} % *** Enter the WACV Paper ID here
\def\confName{WACV}
\def\confYear{2027}

\title{Adapt or Sparsify? Foundation Models for Imbalanced SAR Ship Classification}

\author{Ch Muhammad Awais
\quad
Marco Reggiannini
\quad
Davide Moroni\\
Institute of Information Science and Technologies (ISTI-CNR)\\
National Research Council of Italy, Pisa, Italy\\
{\tt\small \{firstname.lastname\}@isti.cnr.it}\\
Accepted as a full paper at MaCVi @ WACV 2027
}

\begin{document}
\maketitle
\begin{abstract}
In Synthetic Aperture Radar ship classification, rare ship types are both underrepresented and difficult to discriminate, as small, low-resolution targets provide few distinctive features. Sparse representations, which encode each image with a small number of active features, are a plausible means of isolating such features, but their effect on foundation models under class imbalance has received little attention. Objective of this work is to evaluate all the possible combinations of low-rank adaptation techniques, sparse autoencoders and class-weighted loss on eight foundation models and two benchmark datasets. Our results show that the beneficial effect of sparsity varies depending on the training order in the processing pipeline: when applied to frozen features or trained jointly with adaptation, sparsity lowers macro-F1. When applied after adaptation and combined with a reweighted classifier, it gives the highest macro-F1 and balanced accuracy on OpenSARShip (0.489 and 0.503, against 0.425 and 0.481 for a reweighted classifier on frozen features), although its tail recall (0.308) remains below that of the frozen reweighted classifier (0.349). On top of adaptation and reweighting, the sparse autoencoder raises OpenSARShip tail recall by 0.054 in all six ViT-B models. Latent allocation analysis reveals that staged sparse autoencoders assign rare classes only 0.48 to 0.79 of an equal share of latents, which may explain why sparsity benefits the tail only when combined with reweighting. These findings indicate that foundation models should be adapted before sparsification, and motivate class-aware sparsity for rare-class recognition. Full code is available at: \url{https://github.com/cm-awais/sarsae}
\end{abstract}    
\section{Introduction}
\label{sec:intro}
Synthetic Aperture Radar (SAR) ship classification is important for maritime traffic monitoring due to the weather-independent operation of SAR \cite{awais2026survey}, and can also reveal vessels that switch off their transponders \cite{paolo2022xview3}. SAR ship data, however, faces two main challenges: (1) the datasets are naturally imbalanced, as some ship types are far more common at sea than others \cite{hou2020fusar, huang2017opensarship}; and (2) ships often cover only a few pixels, leaving very few details for a deep learning model to recognize \cite{guo2023closely}. Techniques such as super-resolution or data augmentation may help little here, as small targets offer little detail to recover, and most of these techniques are designed for optical imagery \cite{guo2026hlnet}. Rare ship types are hit hardest by both problems: they have the fewest training examples and the fewest distinctive features.

This scarcity of labeled examples limits models trained from scratch. Foundation models reduce the dependence on labeled data~\cite{rs18193392, hou2026sar}: they are pretrained on large amounts of data with self-supervised or weakly supervised objectives, such as masked reconstruction \cite{he2022masked}, self-distillation \cite{oquab2023dinov2, simeoni2025dinov3} or contrastive learning \cite{radford2021learningtransferablevisualmodels}, which enables them to extract general features that represent the data well. Models pretrained on SAR \cite{li2024predicting, li2025saratr} and on multi-sensor remote sensing data \cite{xiong2024neural} are now available alongside general-purpose models trained on natural images. These models can be adapted to a specific task through full fine-tuning or parameter-efficient methods such as Low-Rank Adaptation (LoRA) \cite{hu2022lora}, which trains a small number of additional parameters. However, foundation models are rarely evaluated in imbalanced classification settings, and only a few works have applied them to SAR ship classification \cite{awais2026cgc, awais2026cross, awais2026addressing}. How they behave on rare ship types, and how they should be adapted for them, is therefore not well understood.

When only a few features distinguish a rare class, representations that rely on a few active features are a natural candidate for this problem. A sparse autoencoder (SAE) describes each input with only a few active features out of a large dictionary \cite{cunningham2024sparse, gao2025scaling}, and has been used to obtain more interpretable representations of large models, although standard SAEs tend to miss rare concepts~\cite{muhamed-etal-2025-decoding}. If a rare ship type is characterized by a handful of distinctive cues, a sparse code could isolate them and make them easier to classify. At the same time, class imbalance is commonly addressed by reweighting the loss in favor of rare classes \cite{10972626}. It remains unclear whether sparsity helps rare classes recognition at all, and how it interacts with adaptation and loss reweighting.

\begin{figure*}[t]
\centering
\includegraphics[width=0.85\textwidth]{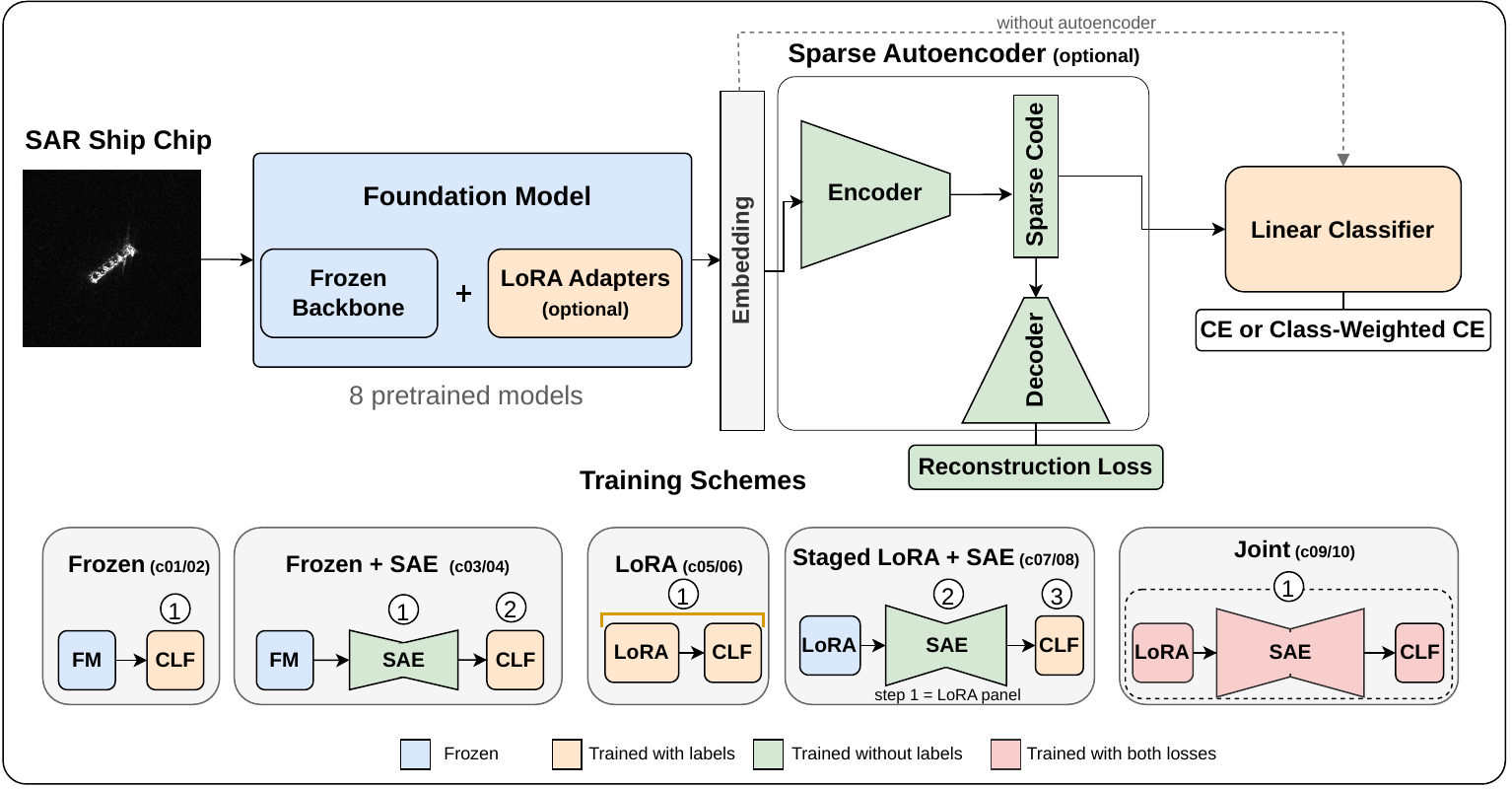}
\caption{Study design. Top: a SAR chip is encoded by a foundation model, frozen or adapted with LoRA, and classified by a linear head (CE or WCE), directly or through the sparse code of a TopK sparse autoencoder. Bottom: the five training schemes; circled numbers give the order of training steps. Table~\ref{tab:configs} lists the corresponding configurations.}
\label{fig:method}
\end{figure*}

In this work, we ask whether sparse features help foundation models in the recognition of rare SAR ship types, and whether it matters if sparsity is applied before, after or together with adaptation. Our results show that sparsity preserves macro-F1 only when it follows adaptation; on frozen features, it raises tail recall only with a reweighted loss and at a large cost to the frequent classes. Adaptation should therefore come before sparsification. To our knowledge, this is the first study to examine how sparse autoencoders interact with adaptation and loss reweighting for imbalanced SAR ship classification. Our contributions are as follows:
%adaptation. Our results show that it does: sparsity helps rare classes only when it follows adaptation, and adaptation should therefore come before sparsification. Our contributions are as follows:

\begin{itemize}
    \item A controlled study of adaptation (LoRA), feature sparsity (TopK sparse autoencoders) and loss reweighting, covering all their combinations on eight foundation models and two imbalanced SAR ship benchmarks.
    \item Evidence that the effect of sparsity depends on the training order: sparse codes from frozen features lower macro-F1 in every model, whereas sparsity applied after adaptation matches adaptation alone in macro-F1 and, with loss reweighting, raises OpenSARShip tail recall in all six ViT-B models.
    % \item Evidence that the effect of sparsity depends on the training order: sparse codes from frozen features degrade performance in every model, whereas sparsity applied after adaptation no longer harms it and gives the highest mean macro-F1 on both benchmarks.
    \item A latent allocation analysis showing that sparse autoencoders under-allocate rare classes in imbalanced image classification, and that joint training with learned loss weights collapses the representation.
    % \item Practical guidelines, supported by the findings on FUSAR-Ship, are provided: in a nutshell, adaptation mainly closes the domain gap of natural-image models and  reweighting trades precision for tail recall.
    \item Practical guidelines, supported by two further findings: adaptation mainly closes the domain gap of natural-image models (on FUSAR-Ship), and loss reweighting trades precision for tail recall.
\end{itemize}
\section{Methodology}
\label{sec:method}
We study three factors for imbalanced SAR ship classification with foundation models: adaptation (LoRA), feature sparsity (TopK sparse autoencoders, SAEs) and loss reweighting. Their combinations give ten configurations, trained under five schemes (Fig.~\ref{fig:method}, Table~\ref{tab:configs}).

\begin{table}[htbp]
\centering
\caption{Configurations. Each is run with CE (odd) and WCE (even).}
\label{tab:configs}
\footnotesize
\setlength{\tabcolsep}{3.5pt}
\begin{tabular}{@{}lccl@{}}
\toprule
Config & LoRA & SAE & Training \\
\midrule
c01/c02 & -- & -- & head on frozen $\mathbf{e}$ \\
c03/c04 & -- & \checkmark & staged: SAE, then head \\
c05/c06 & \checkmark & -- & end to end \\
c07/c08 & \checkmark & \checkmark & staged: LoRA, then SAE, then head \\
c09/c10 & \checkmark & \checkmark & joint, learned loss weights \\
\bottomrule
\end{tabular}
\end{table}

\subsection{Datasets}
We use OpenSARShip \cite{huang2017opensarship} and FUSAR-Ship \cite{hou2020fusar} with fixed train/validation/test splits and four classes each, two frequent (head) and two rare (tail) (Table~\ref{tab:data}). Chips are resized to $224{\times}224$ with bicubic interpolation and scaled to $[0,1]$ by dividing the 8-bit intensities by 255. %No augmentation is used.

\begin{table}[ht]
\centering
\caption{Classes and number of images (train/val/test). Tail classes in bold. IR: imbalance ratio of the training set.}
\label{tab:data}
\footnotesize
\setlength{\tabcolsep}{4pt}
\begin{tabular}{@{}llr@{}}
\toprule
Dataset & Class & Train / Val / Test \\
\midrule
\multirow{4}{*}{\shortstack[l]{OpenSARShip\\(IR 38.2)}} & Cargo & 8484 / 1060 / 1062 \\
 & Tanker & 2920 / 365 / 365 \\
 & \textbf{Dredging} & 227 / 28 / 29 \\
 & \textbf{Fishing} & 222 / 27 / 29 \\
\midrule
\multirow{4}{*}{\shortstack[l]{FUSAR-Ship\\(IR 11.5)}} & Cargo & 1354 / 169 / 170 \\
 & Fishing & 628 / 78 / 79 \\
 & \textbf{Bulk} & 218 / 27 / 28 \\
 & \textbf{Tanker} & 118 / 14 / 16 \\
\bottomrule
\end{tabular}
\end{table}

\subsection{Foundation models}
We evaluate eight foundation models. Six ViT-B-sized encoders form the main comparison, grouped by pretraining domain: SAR (SAR-JEPA~\cite{li2024predicting}, ViT-B/16; SARATR-X~\cite{li2025saratr}, HiViT-B), multi-sensor remote sensing (DOFA~\cite{xiong2024neural}, ViT-B/16) and natural images (DINOv2~\cite{oquab2023dinov2}, ViT-B/14; CLIP~\cite{radford2021learningtransferablevisualmodels}, ViT-B/16; DINOv3~\cite{simeoni2025dinov3}, ViT-B/16). Two DINOv3 ViT-L/16 models, pretrained on web and satellite imagery respectively, serve as a domain probe. Single-channel chips are replicated to the input channels each model expects (three for RGB models; two for DOFA, with its Sentinel-1 wavelength encoding) and normalized with the model's pretraining statistics. Each encoder yields a pooled embedding $\mathbf{e}\in\mathbb{R}^{d}$ ($d{=}768$ for ViT-B; 512 for SARATR-X; 1024 for ViT-L) from its default pooling. SARATR-X was pretrained without labels on a collection that includes all OpenSARShip images~\cite{li2025saratr}, so its OpenSARShip results are not fully held out; FUSAR-Ship was excluded from that collection. SAR-JEPA was pretrained on neither benchmark~\cite{li2024predicting}. %(class token or mean of patch tokens).

\subsection{Adaptation}
% ORIGINAL FORUMLATION V1
% We use LoRA in its standard formulation~\cite{hu2022lora}, which adapts a frozen model by adding a trainable low-rank update to selected weight matrices. We apply it to the fused query-key-value projection $W_{qkv}\in\mathbb{R}^{3d\times d}$ of every attention block, which maps each token of width $d$ to its query, key and value vectors:
% \begin{equation}
% W_{qkv}' = W_{qkv} + \tfrac{\alpha}{r}\,BA,\quad B\in\mathbb{R}^{3d\times r},\; A\in\mathbb{R}^{r\times d}
% \end{equation}
% where only $A$ and $B$ are trained, the rank $r\ll d$ limits the number of new parameters, and $\alpha/r$ scales the update. $B$ is initialized to zero, so training starts from the pretrained model. We use $r{=}8$, $\alpha{=}16$ and dropout $0.1$ on the input of the low-rank branch, while all pretrained weights stay frozen. These are common default values, kept fixed for all models without tuning. Since all eight models use fused $W_{qkv}$ layers, the same adaptation applies to every model (0.29\,M trainable LoRA parameters for ViT-B, 0.33\,M for HiViT-B, 0.79\,M for ViT-L).
% REDUCED FORMULATION V2
We use LoRA in its standard formulation~\cite{hu2022lora}, which adapts a frozen weight matrix $W\in\mathbb{R}^{p\times q}$ by adding a trainable low-rank update:
\begin{equation}
W' = W + \tfrac{\alpha}{r}\,BA,\quad B\in\mathbb{R}^{p\times r},\; A\in\mathbb{R}^{r\times q},
\end{equation}
where only $A$ and $B$ are trained, the rank $r\ll\min(p,q)$ limits the number of new parameters, and $\alpha/r$ scales the update. $B$ is initialized to zero, so training starts from the pretrained model. We apply LoRA to the fused query-key-value projection of every attention block, with $r{=}8$, $\alpha{=}16$ and dropout $0.1$ on the input of the low-rank branch. These are common default values, kept fixed for all models without tuning.

\subsection{Sparsity}
% The TopK SAE ~\cite{gao2025scaling} with an additional encoder bias and ReLU extracts the $m$ entries of its sparse code latents. The embedding $\mathbf{e}\in\mathbb{R}^{d}$ is normalized to unit length, $\bar{\mathbf{e}}=\mathbf{e}/\lVert\mathbf{e}\rVert_2$, encoded into a sparse code $\mathbf{z}\in\mathbb{R}^{m}$ with $m{=}4d$, and decoded back:
Our SAE follows the TopK design of~\cite{gao2025scaling}, with an additional encoder bias and ReLU, and we call the entries of its sparse code latents. The embedding $\mathbf{e}\in\mathbb{R}^{d}$ is normalized to unit length, $\bar{\mathbf{e}}=\mathbf{e}/\lVert\mathbf{e}\rVert_2$, encoded into a sparse code $\mathbf{z}\in\mathbb{R}^{m}$ with $m{=}4d$, and decoded back:
% A sparse autoencoder (SAE) rewrites an embedding as a combination of a few features, called latents, chosen from a larger learned dictionary. We use the TopK SAE of~\cite{gao2025scaling}, with an additional encoder bias and ReLU. %the unit-normalized embedding $\bar{\mathbf{e}}=\mathbf{e}/\lVert\mathbf{e}\rVert_2$ is encoded into a sparse code of width $m{=}4d$:
% The embedding $\mathbf{e}\in\mathbb{R}^{d}$ is first normalized to unit length, $\bar{\mathbf{e}}=\mathbf{e}/\lVert\mathbf{e}\rVert_2$, then encoded into a sparse code $\mathbf{z}\in\mathbb{R}^{m}$ of width $m{=}4d$ and decoded back:
\begin{align}
\mathbf{z} &= \mathrm{TopK}_{k}\big(\mathrm{ReLU}(W_{e}(\bar{\mathbf{e}}-\mathbf{b}_{d})+\mathbf{b}_{e})\big),\\
\hat{\mathbf{e}} &= W_{d}\,\mathbf{z}+\mathbf{b}_{d},\qquad \mathcal{L}_{\mathrm{rec}}=\lVert\bar{\mathbf{e}}-\hat{\mathbf{e}}\rVert_2^2,
\end{align}
where $W_e$, $\mathbf{b}_e$ are the encoder weights and bias, the columns of the decoder $W_d$ form the dictionary, and $\mathbf{b}_d$ is a bias shared by encoder and decoder. $\mathrm{TopK}_k$ keeps the $k{=}32$ largest activations and zeroes the rest, so sparsity is fixed by the architecture and needs no penalty term (such as an L1 term) in the loss. The SAE is trained to minimize the reconstruction loss $\mathcal{L}_{\mathrm{rec}}$, with decoder columns kept at unit norm and $W_e$ initialized as $W_d^{\top}$; unlike~\cite{gao2025scaling}, we use no auxiliary loss to reactivate latents that are never activated.
% where $W_e\in\mathbb{R}^{m\times d}$ and $\mathbf{b}_e$ are the encoder weights and bias, $W_d\in\mathbb{R}^{d\times m}$ is the decoder, whose columns form the dictionary, and $\mathbf{b}_d$ is a shared bias that is subtracted before encoding and added back after decoding. $\mathrm{TopK}_k$ keeps the $k{=}32$ largest activations and sets the rest to zero, so every image is described by at most 32 latents. Sparsity is thus fixed by the architecture and needs no penalty weight. The SAE is trained to minimize the reconstruction error $\mathcal{L}_{\mathrm{rec}}$. The decoder columns are initialized and kept at unit norm, and $W_e$ is initialized as $W_d^{\top}$. We do not use the auxiliary loss of~\cite{gao2025scaling} that reactivates latents which never fire.
% where $\mathrm{TopK}_k$ keeps the $k{=}32$ largest activations and sets the rest to zero. Sparsity is thus fixed by the architecture and needs no penalty weight. The decoder columns are initialized and kept at unit norm, and $W_e$ is initialized as $W_d^{\top}$. We do not use the auxiliary dead-latent loss of~\cite{gao2025scaling}.

\subsection{Classification losses}
A linear head maps the unnormalized $\mathbf{e}$ or $\mathbf{z}$ to class scores. We use cross-entropy (CE) or class-weighted cross-entropy (WCE) with $w_c=N/(K\,n_c)$, where $n_c$ is the number of training images of class $c$, $N$ the total number of training images and $K{=}4$ the number of classes. This gives every class the same total weight while keeping the mean weight per image at one.

\subsection{Training schemes and configurations}
Table~\ref{tab:configs} lists the ten configurations. \emph{Frozen} configurations train only the head. \emph{LoRA} configurations train LoRA and the head end to end. \emph{Staged} SAE configurations first train the SAE on fixed embeddings without labels, then a head on its codes; for c07/c08 the embeddings come from the best c05/c06 checkpoint of the same seed. Since the SAE is trained without labels, c03 and c04 share the same SAE. \emph{Joint} configurations train LoRA, SAE and head together, weighting the two losses with learned uncertainties, using the regression form of~\cite{8578879} for both terms:
\begin{equation}
\mathcal{L} = \frac{1}{2\sigma_1^{2}}\mathcal{L}_{\mathrm{cls}} + \frac{1}{2\sigma_2^{2}}\mathcal{L}_{\mathrm{rec}} + \log\sigma_1 + \log\sigma_2 ,
\end{equation}
where $\mathcal{L}_{\mathrm{cls}}$ is the classification loss (CE or WCE) of the head, and $\sigma_1,\sigma_2$ are learnable scalars, trained with the network and parametrized as $s_i=\log\sigma_i^{2}$ for numerical stability.

\begin{table*}[htbp]
\centering
% \caption{Test macro-F1 with best configuration per model in bold. Pretraining: SAR, multi-sensor remote sensing (MS), natural images (NI), satellite optical (Sat). The two ViT-L models form the domain probe and are not part of the ViT-B mean.}
\caption{Test macro-F1 (mean over three seeds); best configuration per model in bold. Pretraining: SAR, multi-sensor remote sensing (MS), natural images (NI), satellite optical (Sat). The two ViT-L models form the domain probe and are not part of the ViT-B mean.}
\label{tab:main}
\footnotesize
\setlength{\tabcolsep}{6pt}
\begin{tabular}{@{}llcccccccccc@{}}
\toprule
 & & \multicolumn{2}{c}{Frozen} & \multicolumn{2}{c}{Frozen + SAE} & \multicolumn{2}{c}{LoRA} & \multicolumn{2}{c}{Staged LoRA + SAE} & \multicolumn{2}{c}{Joint} \\
\cmidrule(lr){3-4}\cmidrule(lr){5-6}\cmidrule(lr){7-8}\cmidrule(lr){9-10}\cmidrule(l){11-12}
Model & Pretr. & c01 CE & c02 WCE & c03 CE & c04 WCE & c05 CE & c06 WCE & c07 CE & c08 WCE & c09 CE & c10 WCE \\
\midrule
\multicolumn{12}{@{}l}{\textit{OpenSARShip}} \\
SAR-JEPA & SAR & .457 & .395 & .303 & .336 & .432 & \textbf{.466} & .442 & .446 & .396 & .389 \\
SARATR-X & SAR & .448 & .410 & .246 & .332 & .507 & .530 & .496 & \textbf{.546} & .458 & .438 \\
DOFA & MS & .457 & .454 & .321 & .347 & .487 & .502 & .481 & \textbf{.527} & .450 & .399 \\
DINOv2 & NI & .444 & .440 & .386 & .376 & \textbf{.464} & .456 & .434 & .455 & .452 & .371 \\
CLIP & NI & .408 & .415 & .355 & .366 & .480 & .463 & .462 & \textbf{.492} & .450 & .339 \\
DINOv3-B & NI & .438 & .436 & .399 & .370 & .477 & \textbf{.480} & .472 & .469 & .430 & .396 \\
\cmidrule(l){1-12}
\textit{Mean ViT-B} &  & .442 & .425 & .335 & .354 & .474 & .483 & .465 & \textbf{.489} & .439 & .389 \\
\cmidrule(l){1-12}
DINOv3-L (web) & NI & .417 & .432 & .391 & .376 & .456 & .457 & .452 & \textbf{.484} & .450 & .398 \\
DINOv3-L (sat) & Sat & .446 & .416 & .374 & .346 & \textbf{.481} & .467 & .451 & .470 & .442 & .418 \\
\midrule
\multicolumn{12}{@{}l}{\textit{FUSAR-Ship}} \\
SAR-JEPA & SAR & .725 & .713 & .554 & .567 & \textbf{.735} & .714 & .730 & .692 & .717 & .666 \\
SARATR-X & SAR & .729 & .681 & .261 & .506 & .728 & .749 & \textbf{.765} & .754 & .748 & .705 \\
DOFA & MS & .720 & .728 & .625 & .587 & .712 & .710 & \textbf{.735} & .723 & .704 & .678 \\
DINOv2 & NI & .650 & .643 & .599 & .589 & .747 & .754 & .727 & \textbf{.760} & .693 & .736 \\
CLIP & NI & .658 & .691 & .615 & .621 & .753 & .725 & \textbf{.754} & .742 & .740 & .733 \\
DINOv3-B & NI & .646 & .622 & .549 & .567 & .751 & \textbf{.766} & .738 & .759 & .647 & .722 \\
\cmidrule(l){1-12}
\textit{Mean ViT-B} &  & .688 & .680 & .534 & .573 & .738 & .736 & \textbf{.741} & .738 & .708 & .707 \\
\cmidrule(l){1-12}
DINOv3-L (web) & NI & .668 & .663 & .554 & .585 & .750 & .743 & .738 & \textbf{.754} & .720 & .750 \\
DINOv3-L (sat) & Sat & .738 & .744 & .669 & .612 & .746 & \textbf{.763} & .744 & .760 & .727 & .743 \\
\bottomrule
\end{tabular}
\end{table*}

\subsection{Implementation details}
All models use AdamW with weight decay $0.01$, gradient clipping at $1.0$ and early stopping on validation macro-F1; the epoch with the best validation macro-F1 is evaluated once on the test set. Heads on fixed features (c01--c04, c07, c08) use learning rate $10^{-2}$, batch size 256, at most 300 epochs and patience 50; we verified that they reach a macro-F1 comparable to a fully converged logistic regression. Staged SAEs use learning rate $10^{-3}$, batch size 256, at most 100 epochs and early stopping (patience 25) on validation reconstruction error. LoRA and joint configurations (c05, c06, c09, c10) use batch size 64, at most 50 epochs, patience 10 and mixed precision, with learning rate $10^{-3}$ for head, SAE and $s_i$, and $5{\times}10^{-4}$ for LoRA, selected from $\{10^{-4},5{\times}10^{-4},10^{-3}\}$ by mean validation macro-F1 of c06 for SAR-JEPA and DINOv2 on both datasets, and reused for all models and for c09/c10. Batches are sampled uniformly at random, so WCE is the only imbalance correction. Every configuration is run with three seeds on all eight models and both datasets (480 runs), which took about 30 GPU-hours on NVIDIA A100 GPUs.
%Every configuration is run with three seeds on all eight models and both datasets (480 runs), which took about 30 GPU-hours on NVIDIA A100 GPUs.

\subsection{Evaluation and analysis}
We report test macro-F1 (primary), per-class recall, tail recall (mean recall of the two tail classes) and balanced accuracy, as means over seeds. To estimate the effect of each factor, we compare pairs of configurations that differ in one factor, average the difference over seeds per model, and report the mean effect and the number of the six ViT-B models that improve, with an exact two-sided Wilcoxon signed-rank test and Holm correction within each dataset and metric. For LoRA-based configurations, WCE also changes the adapted backbone and, for c07/c08, the SAE, so these comparisons measure WCE applied to the whole pipeline.

\textbf{Latent allocation.} For each SAE we compute the codes of all training images. A latent is \emph{active} if it fires on at least one training image, and is assigned to the class with the highest mean activation, $\arg\max_c \mathbb{E}_{x\in c}[z_j]$, which does not favor large classes. We report the share of active latents owned by the tail classes relative to an equal share (0.5 for two of four classes).

\textbf{Visual explanations.} For one test image per class, we compute Grad-CAM~\cite{8237336} for the true class on the patch tokens entering the last transformer block, and analogous maps for the three most active SAE latents, using the seed-0 model of each configuration. Fig.~\ref{fig:xai} shows the Grad-CAM maps for one of these images.
% \textbf{Visual explanations.} For one test image per class, we compute Grad-CAM~\cite{gradcam} for the true class on the patch tokens entering the last transformer block, and analogous maps for the three most active SAE latents, using the seed-0 model of each configuration.

\section{Results}
\label{sec:results}

We report test-set results as means over three seeds; unless stated otherwise, summary values are further averaged over the six ViT-B models. The seed standard deviation of macro-F1 has a median of 0.016 and lies below 0.034 for 90\% of the model--configuration pairs, so we interpret differences below about 0.03 with caution. With six models, the smallest attainable two-sided Wilcoxon $p$-value is 0.031, and no comparison remains significant after Holm correction; the consistency of an effect across models is therefore our main evidence.

\subsection{Overall performance}
Table~\ref{tab:main} gives macro-F1 for all models and configurations, and Table~\ref{tab:overview} summarizes each configuration. OpenSARShip is considerably harder than FUSAR-Ship: frozen macro-F1 is 0.44 against 0.69, and the tail classes reach a recall of only 0.19 against 0.72. 
The best mean macro-F1 is obtained by staged LoRA + SAE on both datasets, with WCE on OpenSARShip (c08, 0.489) and CE on FUSAR-Ship (c07, 0.741), but its margin over LoRA alone is within seed noise (0.006 and 0.003). On OpenSARShip, c08 also yields the highest balanced accuracy (0.503, against 0.481 for c02).
% The best mean macro-F1 is obtained by staged LoRA + SAE on both datasets, with WCE on OpenSARShip (c08, 0.489) and CE on FUSAR-Ship (c07, 0.741), although on FUSAR-Ship c05..c08 lie within 0.005. On OpenSARShip, c08 also yields the highest balanced accuracy (0.503 against 0.428 for c01). 
The highest tail recall on OpenSARShip is obtained by c04 (0.468), but with the lowest macro-F1 of all WCE configurations (0.354), as Cargo recall drops from 0.708 (c02) to 0.565. No configuration recognizes OpenSARShip Dredging reliably: averaged over the six ViT-B models, its recall stays below 0.33 in every configuration.

\begin{table}[htbp]
\centering
\caption{Summary per configuration: macro-F1, tail recall and balanced accuracy. Best value per column in bold.}
\label{tab:overview}
\footnotesize
\setlength{\tabcolsep}{4.0pt}
\begin{tabular}{@{}lcccccc@{}}
\toprule
 & \multicolumn{3}{c}{OpenSARShip} & \multicolumn{3}{c}{FUSAR-Ship} \\
\cmidrule(lr){2-4}\cmidrule(l){5-7}
Config & F1 & Tail & BAcc & F1 & Tail & BAcc \\
\midrule
c01 Frozen, CE        & .442 & .189 & .428 & .688 & .722 & .685 \\
c02 Frozen, WCE       & .425 & .349 & .481 & .680 & .758 & .699 \\
c03 Frozen+SAE, CE           & .335 & .079 & .323 & .534 & .437 & .521 \\
c04 Frozen+SAE, WCE          & .354 & \textbf{.468} & .500 & .573 & .743 & .653 \\
c05 LoRA, CE          & .474 & .208 & .454 & .738 & .771 & .724 \\
c06 LoRA, WCE         & .483 & .255 & .476 & .736 & .794 & .737 \\
c07 LoRA+SAE, CE      & .465 & .165 & .435 & \textbf{.741} & .748 & .715 \\
c08 LoRA+SAE, WCE     & \textbf{.489} & .308 & \textbf{.503} & .738 & \textbf{.799} & \textbf{.744} \\
c09 Joint, CE         & .439 & .175 & .428 & .708 & .765 & .704 \\
c10 Joint, WCE        & .389 & .250 & .404 & .707 & .797 & .713 \\
\bottomrule
\end{tabular}
\end{table}

\subsection{Effect of adaptation}
LoRA improves macro-F1 on both datasets (Table~\ref{tab:effects}): by 0.033 (5/6) and 0.058 (6/6) on OpenSARShip and by 0.050 (4/6) and 0.057 (5/6) on FUSAR-Ship, for CE and WCE respectively. The gain depends on the pretraining domain. On FUSAR-Ship, the three natural-image models gain 0.099 on average with CE, whereas the SAR models gain 0.005 and DOFA loses 0.008. On OpenSARShip 
the gains are smaller on average (natural images 0.044, DOFA 0.030, SAR 0.017) and vary strongly between models, from $-$0.025 for SAR-JEPA to 0.072 for CLIP.
% the gains are smaller and more uniform (natural images 0.044, DOFA 0.030, SAR 0.017). 
With WCE on OpenSARShip, LoRA lowers tail recall in all six models ($-$0.094) while raising macro-F1. 
The domain probe shows the same pattern: on FUSAR-Ship, satellite pretraining outperforms web pretraining by 0.076 with frozen features (mean of c01 and c02), but only by 0.008 after LoRA (mean of c05 and c06). On OpenSARShip the difference is small in both cases (0.007 and 0.018).

\begin{table}[htbp]
\centering
\caption{Effect of each factor: change from configuration A to B in macro-F1 and tail recall, averaged over seeds per model; in parentheses, the number of the six ViT-B models that improve.}
\label{tab:effects}
\scriptsize
\setlength{\tabcolsep}{4.9pt}
\begin{tabular}{@{}llcccc@{}}
\toprule
 & & \multicolumn{2}{c}{OpenSARShip} & \multicolumn{2}{c}{FUSAR-Ship} \\
\cmidrule(lr){3-4}\cmidrule(l){5-6}
Factor & A$\to$B & $\Delta$F1 & $\Delta$Tail & $\Delta$F1 & $\Delta$Tail \\
\midrule
\multirow{2}{*}{LoRA}        & c01$\to$c05 & $+$.033 (5) & $+$.019 (4) & $+$.050 (4) & $+$.048 (5) \\
                             & c02$\to$c06 & $+$.058 (6) & $-$.094 (0) & $+$.057 (5) & $+$.037 (3) \\
\midrule
\multirow{2}{*}{SAE, frozen} & c01$\to$c03 & $-$.107 (0) & $-$.110 (0) & $-$.154 (0) & $-$.286 (0) \\
                             & c02$\to$c04 & $-$.071 (0) & $+$.120 (5) & $-$.107 (0) & $-$.015 (1) \\
\multirow{2}{*}{SAE, LoRA}   & c05$\to$c07 & $-$.010 (1) & $-$.043 (0) & $+$.004 (3) & $-$.023 (2) \\
                             & c06$\to$c08 & $+$.007 (3) & $+$.054 (6) & $+$.002 (4) & $+$.004 (3) \\
\midrule
\multirow{2}{*}{Joint vs.\ staged} & c07$\to$c09 & $-$.025 (1) & $+$.011 (3) & $-$.033 (0) & $+$.018 (3) \\
                             & c08$\to$c10 & $-$.101 (0) & $-$.058 (0) & $-$.032 (0) & $-$.002 (3) \\
\midrule
\multirow{5}{*}{WCE vs.\ CE} & c01$\to$c02 & $-$.017 (1) & $+$.160 (6) & $-$.008 (2) & $+$.035 (5) \\
                             & c03$\to$c04 & $+$.019 (4) & $+$.390 (6) & $+$.039 (4) & $+$.306 (6) \\
                             & c05$\to$c06 & $+$.008 (4) & $+$.047 (5) & $-$.001 (3) & $+$.024 (4) \\
                             & c07$\to$c08 & $+$.025 (5) & $+$.144 (6) & $-$.003 (2) & $+$.051 (5) \\
                             & c09$\to$c10 & $-$.051 (0) & $+$.075 (6) & $-$.001 (2) & $+$.032 (4) \\
\bottomrule
\end{tabular}
\end{table}

\subsection{Effect of sparsity}
Sparse codes from frozen features reduce macro-F1 in every model, by 0.107 and 0.071 on OpenSARShip and by 0.154 and 0.107 on FUSAR-Ship (CE and WCE). With CE, tail recall drops as well, to 0.079 on OpenSARShip and 0.437 on FUSAR-Ship. On LoRA features, an SAE with the same configuration changes macro-F1 by at most 0.010 on average. With WCE on OpenSARShip, it raises tail recall by 0.054 in all six models (c06$\to$c08); on FUSAR-Ship the corresponding change is 0.004.

\subsection{Joint training}
Training LoRA, SAE and head jointly is worse than the staged alternative: macro-F1 decreases by 0.033 and 0.032 on FUSAR-Ship (CE and WCE), with no model improving, and by 0.101 on OpenSARShip with WCE, again with no model improving. Compared with LoRA alone, joint training lowers macro-F1 by 0.035 and 0.094 on OpenSARShip (no model improves) and by 0.030 on FUSAR-Ship for both losses (one model improves).
% Training LoRA, SAE and head jointly is worse than the staged alternative on both datasets: macro-F1 decreases by 0.032 and 0.033 on FUSAR-Ship in all six models, and by 0.101 on OpenSARShip with WCE (0/6). Compared with LoRA alone, joint training lowers macro-F1 by 0.035 (0/6) and 0.094 (0/6) on OpenSARShip and by 0.030 (1/6) on FUSAR-Ship for both losses. 
The learned loss weights favor reconstruction, strongly only on OpenSARShip: the ratio $\sigma_1^{2}/\sigma_2^{2}$ of the reconstruction to the classification weight is 1.2 and 1.4 on FUSAR-Ship, and 3.6 and 25.7 on OpenSARShip (c09 and c10).

\subsection{Effect of loss reweighting}
On average, WCE increases tail recall in every setting, most strongly on frozen SAE codes ($+$0.390 and $+$0.306) and, on OpenSARShip, on frozen features ($+$0.160) and staged LoRA + SAE features ($+$0.144), all in 6/6 models. Its effect on macro-F1 lies between $-$0.051 and $+$0.039. The gain in tail recall comes with a loss of precision. For OpenSARShip Fishing with frozen features, WCE raises recall from 0.349 to 0.473 but lowers precision from 0.588 to 0.314, so the F1 score of this class decreases from 0.427 to 0.357 (F1 averaged over runs). On staged LoRA + SAE features the trade-off is more favorable: Fishing recall rises from 0.285 to 0.448 while precision falls from 0.582 to 0.407, and macro-F1 improves by 0.025 (5/6).

\begin{table}[htbp]
\centering
% \caption{SAE diagnostics (mean over all eight models and three seeds): share of latents active on the training set, tail latent share relative to an equal share (1 = equal; below 1 = tail under-allocated), and test reconstruction error $\lVert\bar{\mathbf{e}}-\hat{\mathbf{e}}\rVert_2^2$. c04 uses the SAE of c03.}
% \caption{SAE diagnostics (mean over all eight models and three seeds): share of latents active on the training set, tail latent share relative to an equal share (1 = equal; below 1 = tail under-allocated), and test reconstruction error $\lVert\bar{\mathbf{e}}-\hat{\mathbf{e}}\rVert_2^2$. c03 and c04 share the same SAE.}
\caption{SAE diagnostics: share of active latents, tail allocation relative to an equal share, and test reconstruction error.}
\label{tab:latent}
\scriptsize
\setlength{\tabcolsep}{3pt}
\begin{tabular}{@{}lcccccc@{}}
\toprule
 & \multicolumn{3}{c}{OpenSARShip} & \multicolumn{3}{c}{FUSAR-Ship} \\
\cmidrule(lr){2-4}\cmidrule(l){5-7}
Config & Active & Tail/eq. & Rec. & Active & Tail/eq. & Rec. \\
\midrule
% c03 SAE (frozen)         & 9.2\%  & 0.74 & .019 & 10.4\% & 0.79 & .039 \\
c03/c04 SAE (frozen)     & 9.2\%  & 0.74 & .019 & 10.4\% & 0.79 & .039 \\
c07 LoRA+SAE, CE         & 31.0\% & 0.67 & .083 & 30.9\% & 0.53 & .109 \\
c08 LoRA+SAE, WCE        & 38.8\% & 0.65 & .105 & 32.6\% & 0.48 & .114 \\
c09 Joint, CE            & 1.9\%  & 0.68 & .0035 & 2.1\%  & 0.97 & .022 \\
c10 Joint, WCE           & 1.4\%  & 1.50 & .0013 & 1.3\%  & 1.54 & .019 \\
\bottomrule
\end{tabular}
\end{table}

\subsection{Latent allocation}
Table~\ref{tab:latent} reports the share of active latents, the tail allocation (1 = equal share, below 1 = tail under-allocated) and the test reconstruction error, averaged over all eight models and three seeds.
% Table~\ref{tab:latent} reports how SAE latents are used, averaged over all eight models and three seeds. A latent counts as active if it fires on at least one training image; tail allocation is the share of active latents owned by the two tail classes relative to an equal share (1 = equal, below 1 = tail under-allocated); reconstruction error is $\lVert\bar{\mathbf{e}}-\hat{\mathbf{e}}\rVert_2^2$ on the test set. 
% Since the SAE is trained without labels, c03 and c04 share an SAE with the same configuration. 
Staged SAEs on frozen features keep only about 10\% of their latents active, against 31 to 39\% on LoRA features. In all staged SAEs, the tail classes own fewer latents than an equal share, between 0.48 and 0.79 of it. Joint training leaves 1 to 2\% of the latents active and reaches the lowest reconstruction errors, 6 times (FUSAR-Ship) and 80 times (OpenSARShip) below the staged SAE on LoRA features with WCE. With WCE, the few remaining latents are mostly owned by the tail classes (1.50 and 1.54 times an equal share).

\section{Discussion}
\label{sec:discussion}

The clearest result of this study is that the effect of sparsity depends on the features it is applied to. On frozen embeddings, only about 10\% of the SAE latents are ever active (Table~\ref{tab:latent}). 
With $k=32$ active latents per image, the sparse code acts as a narrow bottleneck. %Its reconstruction error is low, so the information it discards is small in norm but appears to be relevant for classification, and the tail classes are affected most: with CE, OpenSARShip tail recall falls to 0.079.
Its reconstruction error is low, so the information it discards is small in norm but appears to be relevant for classification. SAE reconstructions of CLIP embeddings likewise lower zero-shot accuracy, which~\cite{chatzoudis2026beyond} attribute to a gap between features salient for reconstruction and features useful for prediction. The tail classes are affected most: with CE, OpenSARShip tail recall falls to 0.079. 
% With $k{=}32$ active latents per image, the sparse code therefore acts as a narrow bottleneck that discards information the classifier needs, and the tail classes are affected most: with CE, OpenSARShip tail recall falls to 0.079. 
On LoRA-adapted features, about three times more latents remain active, and an SAE with the same configuration no longer lowers macro-F1 (Table~\ref{tab:effects}). Adaptation thus appears to produce embeddings that a sparse code can describe without losing class-relevant information. %A foundation model should be adapted before its features are sparsified.

Even when sparsity does not hurt, it does not by itself benefit the rare classes. In every staged SAE, the tail classes own fewer latents than an equal share would give them (Table~\ref{tab:latent}), although ownership is measured independently of class size. A likely cause is the reconstruction objective: frequent classes dominate the training set and therefore the reconstruction error, so the SAE spends its capacity on them. This would explain why sparsity helps the tail only when combined with reweighting, where the classifier, rather than the SAE, compensates for the imbalance (c06$\to$c08 on OpenSARShip improves tail recall in all six models). %It also suggests a direct remedy for future work: a class-aware sparsity objective, such as a class-balanced reconstruction loss, that allocates latents fairly across classes.

Training adaptation and sparsity together, with learned loss weights, performs worse than both staged training and LoRA alone. A plausible explanation is that, under uncertainty weighting, each learned variance $\sigma_i^{2}$ converges to the value of its loss, so a loss that becomes small receives a large weight. When the encoder is trainable, it can reduce the reconstruction error by making its embeddings simpler rather than more informative. On OpenSARShip, the learned weights favor reconstruction up to 25.7 times the weight of classification. On FUSAR-Ship the ratio stays near 1, yet the representation also collapses, so reweighting alone does not account for it: only 1--2\% of the latents remain active, and the reconstruction error drops far below that of the staged SAEs (Table~\ref{tab:latent}). Staged training avoids this feedback loop, because the SAE cannot change the features it reconstructs. Combining SAEs with fine-tuning therefore requires either separate training or safeguards against this collapse.

Most of the macro-F1 improvement over frozen features comes from adaptation itself, and its size depends on how far the pretraining data lie from SAR. On FUSAR-Ship, LoRA gives large gains to the models pretrained on natural images but almost none to the SAR and multi-sensor models (Sec.~\ref{sec:results}). The domain probe is consistent with this: satellite pretraining outperforms web pretraining clearly with frozen features, but the difference nearly vanishes after LoRA. On OpenSARShip, the gains are smaller on average and vary more between individual models than between pretraining domains. The choice of pretraining domain matters for frozen features, but much less once the model is adapted.

Class-weighted loss raises tail recall in every setting, yet changes macro-F1 only slightly (Table~\ref{tab:effects}). It shifts the decision boundary toward the rare classes, so more tail images are found, but more head images are also incorrectly assigned to the tail, as the drop in Fishing precision on frozen features shows (Sec.~\ref{sec:results}). The trade-off becomes more favorable as the features improve: applied to the whole staged LoRA + SAE pipeline, reweighting increases macro-F1 in five of six models. Recall gains alone can therefore overstate the benefit of reweighting, and per-class precision and recall should be reported alongside macro-F1.
% Class-weighted loss raises tail recall in every setting, yet changes macro-F1 only slightly (Table~\ref{tab:effects}). It shifts the decision boundary toward the rare classes, so more tail images are found, but more head images are also misassigned to the tail. On frozen features, for example, Fishing recall rises from 0.349 to 0.473 while its precision drops from 0.588 to 0.314. The trade-off becomes more favourable as the features improve: on staged LoRA + SAE features, reweighting increases macro-F1 in five of six models. Recall gains alone can therefore overstate the benefit of reweighting, and per-class precision and recall should be reported alongside macro-F1. Some tail classes remain out of reach regardless: OpenSARShip Dredging never exceeds a recall of 0.33.

\begin{figure*}[htbp]
    \centering
    \includegraphics[width=0.85\linewidth]{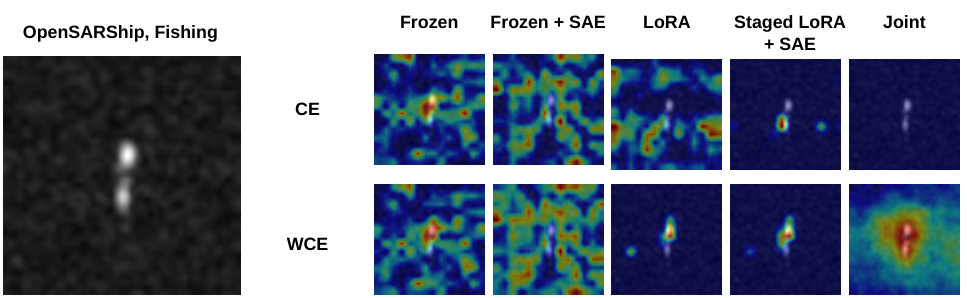}
    \caption{Grad-CAM for the true class (Fishing) on one OpenSARShip test chip, SARATR-X, for each training scheme with CE (top) and WCE (bottom).}
    \label{fig:xai}
\end{figure*}

Fig.~\ref{fig:xai} illustrates how the training scheme changes where a model finds evidence for a rare class. With frozen features, the strongest response lies on the vessel, but it competes with numerous hotspots in the surrounding sea clutter. Sparse codes learned on these features fragment the map further, and the vessel is no longer distinguished from the background, in line with the bottleneck observed in the latent analysis (Table~\ref{tab:latent}). Adaptation changes this picture: LoRA trained with WCE concentrates the evidence on the vessel, and LoRA followed by the SAE localizes it with both losses. Joint training with WCE also covers the vessel, but coarsely and with a large spread into the surroundings, whereas joint training with CE yields no positive evidence for the true class, consistent with its collapsed representation. Localized evidence, however, does not guarantee a correct decision: on this chip, the adapted models misclassify despite focusing on the vessel, while the frozen models are correct with poorly localized maps. As the example is a single, hand-picked image, we treat it as a qualitative illustration that adaptation shifts the evidence for rare classes from clutter to the target, rather than as evidence of classification accuracy.

Our findings translate into three practical guidelines for using sparse features with foundation models on imbalanced SAR data. First, adapt the foundation model and then train the sparse autoencoder separately on the adapted features: sparse codes learned on frozen features lower macro-F1 in every model, and joint training with learned loss weights collapses the representation. Second, combine sparsity with loss reweighting when tail recall matters, since sparse autoencoders under-allocate rare classes. Finally, monitor the share of active latents and their allocation across classes, as both reveal failure modes that aggregate metrics such as macro-F1 do not show.
% Our findings translate into four practical guidelines for using sparse features with foundation models on imbalanced SAR data. First, adapt the foundation model before adding a sparse bottleneck: sparse codes learned on frozen features lower macro-F1 in every model. Second, train the sparse autoencoder separately from the adaptation, since joint training with learned loss weights lets the encoder simplify its features until the representation collapses. Third, combine sparsity with loss reweighting when tail recall matters, because the sparse autoencoder alone allocates its capacity to frequent classes. Finally, monitor the share of active latents and their allocation across classes, as both reveal failure modes that aggregate metrics such as macro-F1 do not show.

% \subsection{Limitations}
% The latent allocation analysis points to the most direct extension: sparsity objectives that allocate latents fairly across classes and keep more of them active, which may let sparse features benefit rare classes without relying on reweighting. 
The latent allocation analysis points to the most direct extension: sparsity objectives that allocate latents fairly across classes and keep more of them active, as explored for rare concepts in language models~\cite{muhamed-etal-2025-decoding} and for task-aligned sparse features in CLIP~\cite{chatzoudis2026beyond}, which may let sparse features benefit rare classes without relying on reweighting.
Extending sparsity from pooled embeddings to image regions could further exploit the few pixels that small ships occupy. Larger SAR benchmarks with more rare-class samples  would enable stronger statistical tests, and data disjoint from all pretraining sets would rule out effects of pretraining exposure. 
% , including data disjoint from all pretraining sets (SARATR-X, for instance, was pretrained on data that include OpenSARShip), would enable stronger statistical tests. 
Finally, combining sparse features with other imbalance remedies, such as class-balanced sampling and logit adjustment, and extending the visual analysis to many images would test how far our findings generalize.
% The latent allocation analysis points to the most direct extension: sparsity objectives that allocate latents fairly across classes and keep more of them active, which may let sparse features benefit rare classes without relying on reweighting. Extending sparsity from pooled embeddings to image regions could further exploit the few pixels that small ships occupy. Larger SAR benchmarks with more rare-class samples would enable stronger statistical tests, and data disjoint from all pretraining sets would rule out effects of pretraining exposure. Finally, combining sparse features with other imbalance remedies, such as class-balanced sampling and logit adjustment, and extending the visual analysis to many images would test how far our findings generalize.
% \section{Conclusion}

% You must include your signed IEEE copyright release form when you submit your finished paper.
% We MUST have this form before your paper can be published in the proceedings.

% Please direct any questions to the production editor in charge of these proceedings at the IEEE Computer Society Press:
% \url{https://www.computer.org/about/contact}.
\section{Conclusion}
\label{sec:conclusion}
We examined whether sparse feature representations help foundation models recognize rare ship types in SAR imagery, and how sparsity interacts with adaptation and loss reweighting. Across eight foundation models and two imbalanced benchmarks, the answer depends on the training order. Sparse codes learned on frozen features lower macro-F1 in every model, and training adaptation and sparsity jointly collapses the representation to a few active latents. Applied after LoRA adaptation and combined with a reweighted classifier, sparsity gives the highest macro-F1 and balanced accuracy on OpenSARShip and improves tail recall over adaptation alone in all six ViT-B models, although most of the macro-F1 gain comes from adaptation itself. Our latent allocation analysis suggests why reweighting is needed: staged sparse autoencoders assign fewer features to rare classes than to frequent ones. We therefore recommend adapting foundation models before sparsifying their features, and see class-aware sparsity, which allocates features fairly across classes, as a promising direction for rare-class recognition in SAR.
{
    \small
    \bibliographystyle{ieeenat_fullname}
    \bibliography{main}

@String(CVPR= {IEEE Conf. Comput. Vis. Pattern Recog.})

@String(ICCV= {Int. Conf. Comput. Vis.})

@String(ICPR = {Int. Conf. Pattern Recog.})

@String(ICLR = {Int. Conf. Learn. Represent.})

@String(CVPR  = {CVPR})

@String(ICCV  = {ICCV})

@String(ICPR  = {ICPR})

@String(ICLR  = {ICLR})

@article{paolo2022xview3,
  title={{XVIEW3-SAR}: Detecting dark fishing activity using synthetic aperture radar imagery},
  author={Paolo, Fernando and Lin, Tsu-ting Tim and Gupta, Ritwik and Goodman, Bryce and Patel, Nirav and Kuster, Daniel and Kroodsma, David and Dunnmon, Jared},
  journal={Advances in Neural Information Processing Systems},
  volume={35},
  pages={37604--37616},
  year={2022}
}

@article{hou2020fusar,
  title={{FUSAR-Ship}: Building a high-resolution {SAR-AIS} matchup dataset of {Gaofen-3} for ship detection and recognition},
  author={Hou, Xiyue and Ao, Wei and Song, Qian and Lai, Jian and Wang, Haipeng and Xu, Feng},
  journal={Science China Information Sciences},
  volume={63},
  number={4},
  pages={140303},
  year={2020},
  publisher={Springer}
}

@article{awais2026survey,
  title={A Survey on {SAR} ship classification using Deep Learning},
  author={Awais, Ch Muhammad and Reggiannini, Marco and Moroni, Davide and Salerno, Emanuele},
  journal={IEEE Journal of Selected Topics in Applied Earth Observations and Remote Sensing},
  year={2026},
  publisher={IEEE}
}

@article{huang2017opensarship,
  title={{OpenSARShip}: A dataset dedicated to {Sentinel-1} ship interpretation},
  author={Huang, Lanqing and Liu, Bin and Li, Boying and Guo, Weiwei and Yu, Wenhao and Zhang, Zenghui and Yu, Wenxian},
  journal={IEEE Journal of Selected Topics in Applied Earth Observations and Remote Sensing},
  volume={11},
  number={1},
  pages={195--208},
  year={2017},
  publisher={IEEE}
}

@article{guo2023closely,
  title={Closely arranged inshore ship detection using a bi-directional attention feature pyramid network},
  author={Guo, Hao and Gu, Dongbing},
  journal={International journal of remote sensing},
  volume={44},
  number={22},
  pages={7106--7125},
  year={2023},
  publisher={Taylor \& Francis}
}

@article{guo2026hlnet,
  title={{HLNet}: A Lightweight Network for Ship Detection in Complex {SAR} Environments},
  author={Guo, Xiaopeng and Deng, Fan and Gong, Jie and Zhang, Jing and Guo, Jiajia and Wang, Yong and Zeng, Yinmei and Li, Gongquan},
  journal={Remote Sensing},
  volume={18},
  number={4},
  pages={577},
  year={2026},
  publisher={MDPI}
}

@Article{rs18193392,
AUTHOR = {Ji, Hong and Gao, Zhi and Gong, Yucheng and Shi, Zhongyu and Zhang, Yuting and Chai, Xuesong and Wang, Jialiang},
TITLE = {Few-Shot Remote Sensing Scene Classification Leveraging Collaboration of Foundation Models},
JOURNAL = {Remote Sensing},
VOLUME = {18},
YEAR = {2026},
NUMBER = {19},
ARTICLE-NUMBER = {3392},
URL = {https://www.mdpi.com/2072-4292/18/19/3392},
ISSN = {2072-4292},
DOI = {10.3390/rs18193392}
}

@inproceedings{he2022masked,
  title={Masked autoencoders are scalable vision learners},
  author={He, Kaiming and Chen, Xinlei and Xie, Saining and Li, Yanghao and Doll{\'a}r, Piotr and Girshick, Ross},
  booktitle={2022 IEEE/CVF conference on computer vision and pattern recognition (CVPR)},
  pages={15979--15988},
  year={2022},
  organization={IEEE}
}

@article{oquab2023dinov2,
  title={{DINOv2}: Learning robust visual features without supervision},
  author={Oquab, Maxime and Darcet, Timoth{\'e}e and Moutakanni, Th{\'e}o and Vo, Huy and Szafraniec, Marc and Khalidov, Vasil and Fernandez, Pierre and Haziza, Daniel and Massa, Francisco and El-Nouby, Alaaeldin and others},
  journal={Transcations on Machine Learning Research (TMLR)},
  year={2023}
}

@article{simeoni2025dinov3,
  title={{DINOv3}},
  author={Sim{\'e}oni, Oriane and Vo, Huy V and Seitzer, Maximilian and Baldassarre, Federico and Oquab, Maxime and Jose, Cijo and Khalidov, Vasil and Szafraniec, Marc and Yi, Seungeun and Ramamonjisoa, Micha{\"e}l and others},
  journal={arXiv preprint arXiv:2508.10104},
  year={2025}
}

@inproceedings{radford2021learningtransferablevisualmodels,
  title={Learning transferable visual models from natural language supervision},
  author={Radford, Alec and Kim, Jong Wook and Hallacy, Chris and Ramesh, Aditya and Goh, Gabriel and Agarwal, Sandhini and Sastry, Girish and Askell, Amanda and Mishkin, Pamela and Clark, Jack and others},
  booktitle={International conference on machine learning},
  pages={8748--8763},
  year={2021},
  organization={PmLR}
}

@ARTICLE{li2024predicting,
  title = {Predicting gradient is better: Exploring self-supervised learning for {SAR ATR} with a joint-embedding predictive architecture},
  journal = {ISPRS Journal of Photogrammetry and Remote Sensing},
  volume = {218},
  pages = {326-338},
  year = {2024},
  issn = {0924-2716},
  doi = {https://doi.org/10.1016/j.isprsjprs.2024.09.013},
  url = {https://www.sciencedirect.com/science/article/pii/S0924271624003514},
  author = {Li, Weijie and Yang, Wei and Liu, Tianpeng and Hou, Yuenan and Li, Yuxuan and Liu, Zhen and Liu, Yongxiang and Liu, Li}
}

@ARTICLE{li2025saratr,
  author={Li, Weijie and Yang, Wei and Hou, Yuenan and Liu, Li and Liu, Yongxiang and Li, Xiang},
  journal={IEEE Transactions on Image Processing}, 
  title={{SARATR-X}: Toward Building a Foundation Model for {SAR} Target Recognition}, 
  year={2025},
  volume={34},
  number={},
  pages={869-884},
  doi={10.1109/TIP.2025.3531988}
}

@article{xiong2024neural,
  title={Neural Plasticity-Inspired Foundation Model for Observing the {Earth} Crossing Modalities},
  author={Xiong, Zhitong and Wang, Yi and Zhang, Fahong and Stewart, Adam J and Hanna, Jo{\"e}lle and Borth, Damian and Papoutsis, Ioannis and Saux, Bertrand Le and Camps-Valls, Gustau and Zhu, Xiao Xiang},
  journal={arXiv preprint arXiv:2403.15356},
  year={2024}
}

@inproceedings{hu2022lora,
title={Lo{RA}: Low-Rank Adaptation of Large Language Models},
author={Edward J Hu and Yelong Shen and Phillip Wallis and Zeyuan Allen-Zhu and Yuanzhi Li and Shean Wang and Lu Wang and Weizhu Chen},
booktitle={International Conference on Learning Representations},
year={2022},
url={https://openreview.net/forum?id=nZeVKeeFYf9}
}

@inproceedings{awais2026cgc,
  title     = {{CGC}: Cluster Geometry Correction for Embedding-Ready {SAR} Ship Classification with Frozen Foundation Models},
  author    = {Awais, Ch Muhammad and Reggiannini, Marco and Moroni, Davide},
  booktitle = {Proceedings of the European Conference on Computer Vision Workshops (ECCVW)},
  year      = {2026},
  url       = {https://openreview.net/forum?id=RiPrhxxZIV}
}

@inproceedings{awais2026cross,
  title     = {Cross-Dataset Transfer and Unknown-Class Detection in Imbalanced {SAR} Ship Classification},
  author    = {Awais, Ch Muhammad and Reggiannini, Marco and Moroni, Davide and Del Corso, Giulio},
  booktitle = {Proceedings of the International Association for Pattern Recognition (IAPR) International Workshops (ICPR)},
  year      = {2026},
  url       = {https://arxiv.org/abs/2609.31658}
}

@inproceedings{awais2026addressing,
  title     = {Enhancing Foundation Models for Imbalanced {SAR} Ship Classification via Targeted Oversampling},
  author    = {Awais, Ch Muhammad and Reggiannini, Marco and Moroni, Davide},
  booktitle = {Proceedings of the International Association for Pattern Recognition (IAPR) International Workshops (ICPR)},
  year      = {2026},
}

@inproceedings{cunningham2024sparse,
  title={Sparse Autoencoders Find Highly Interpretable Features in Language Models},
  author={Cunningham, Hoagy and Ewart, Aidan and Riggs, Logan and Huben, Robert and Sharkey, Lee},
  booktitle={International Conference on Learning Representations (ICLR)},
  year={2024},
  url={https://openreview.net/forum?id=F76bwRSLeK}
}

@inproceedings{gao2025scaling,
  title={Scaling and Evaluating Sparse Autoencoders},
  author={Gao, Leo and Dupr{\'e} la Tour, Tom and Tillman, Henk and Goh, Gabriel and Troll, Rajan and Radford, Alec and Sutskever, Ilya and Leike, Jan and Wu, Jeffrey},
  booktitle={International Conference on Learning Representations (ICLR)},
  year={2025},
  url={https://openreview.net/forum?id=tcsZt9ZNKD}
}

@INPROCEEDINGS{10972626,
  author={Awais, Ch Muhammad and Reggiannini, Marco and Moroni, Davide},
  booktitle={2025 IEEE/CVF Winter Conference on Applications of Computer Vision Workshops (WACVW)}, 
  title={A Framework for Imbalanced {SAR} Ship Classification: Curriculum Learning, Weighted Loss Functions, and a Novel Evaluation Metric}, 
  year={2025},
  volume={},
  number={},
  pages={1485-1493},
  doi={10.1109/WACVW65960.2025.00171}}

@inproceedings{8578879,
  title={Multi-task learning using uncertainty to weigh losses for scene geometry and semantics},
  author={Kendall, Alex and Gal, Yarin and Cipolla, Roberto},
  booktitle={Proceedings of the IEEE conference on computer vision and pattern recognition},
  pages={7482--7491},
  year={2018}
}

@INPROCEEDINGS{8237336,
  author={Selvaraju, Ramprasaath R. and Cogswell, Michael and Das, Abhishek and Vedantam, Ramakrishna and Parikh, Devi and Batra, Dhruv},
  booktitle={2017 IEEE International Conference on Computer Vision (ICCV)}, 
  title={{Grad-CAM}: Visual Explanations from Deep Networks via Gradient-Based Localization}, 
  year={2017},
  volume={},
  number={},
  pages={618--626},
  doi={10.1109/ICCV.2017.74}}

@article{hou2026sar,
  title={{SAR} foundation models: a comprehensive review of data, models, and applications},
  author={Hou, Yingyan and Wu, Haoran and Zhang, Yilong and Liu, Xiangyu and Ren, Chao and Lu, Wanxuan and Yu, Hongfeng and Huang, Yuhong and Diao, Wenhui and Wang, Yixiao and others},
  journal={Science China Information Sciences},
  volume={69},
  number={8},
  pages={180301},
  year={2026},
  publisher={Springer}
}

@inproceedings{chatzoudis2026beyond,
  title     = {Beyond Interpretability: When, Why, and How Sparse Autoencoders Enable Label-Free Visual Steering},
  author    = {Gerasimos Chatzoudis and Zhuowei Li and Gemma E. Moran and Hao Wang and Dimitris N. Metaxas},
  booktitle = {Advances in Neural Information Processing Systems},
  volume    = {39},
  year      = {2026}
}

@inproceedings{muhamed-etal-2025-decoding,
    title = "Decoding Dark Matter: Specialized Sparse Autoencoders for Interpreting Rare Concepts in Foundation Models",
    author = "Muhamed, Aashiq  and
      Diab, Mona T.  and
      Smith, Virginia",
    editor = "Chiruzzo, Luis  and
      Ritter, Alan  and
      Wang, Lu",
    booktitle = "Findings of the {A}ssociation for {C}omputational {L}inguistics: {NAACL} 2025",
    month = apr,
    year = "2025",
    address = "Albuquerque, New Mexico",
    publisher = "Association for Computational Linguistics",
    url = "https://aclanthology.org/2025.findings-naacl.87/",
    doi = "10.18653/v1/2025.findings-naacl.87",
    pages = "1604--1635",
    ISBN = "979-8-89176-195-7"
}
}

\end{document}